\documentclass[smallabstract,smallcaptions,letterpaper]{dccpaper}
\usepackage[T1]{fontenc}
\usepackage{amsmath,amssymb,graphicx,booktabs}
\usepackage{url,cite,placeins,float,needspace}
\usepackage{xcolor,overpic}
\usepackage[hidelinks]{hyperref}

\newlength{\visualcol}
\newlength{\visualzoomwidth}
\newcommand{\visualmainc}[1]{%
  \begin{overpic}[width=\visualcol]{#1}%
    \put(61.719,5.469){\linethickness{0.35pt}\framebox(31.25,31.25){}}%
    \put(24.219,0){\linethickness{0.35pt}\framebox(29.688,29.688){}}%
    \put(62.5,6.5){\colorbox{white}{\tiny\bfseries 1}}%
    \put(25.0,1.0){\colorbox{white}{\tiny\bfseries 2}}%
  \end{overpic}}
\newcommand{\visualcrop}[3]{\fbox{\begin{overpic}[width=\visualzoomwidth,trim=#2,clip]{#1}%
    \put(2,2){\colorbox{white}{\tiny\bfseries #3}}%
  \end{overpic}}}

\newcommand{\visualzoomc}[1]{\makebox[\visualcol][c]{%
  \visualcrop{#1}{158bp 14bp 18bp 34bp}{1}\hspace{1pt}%
  \visualcrop{#1}{62bp 0bp 118bp 52bp}{2}}}
\newcommand{\visualstat}[2]{\colorbox{#1}{\parbox[c][9pt][c]{\visualcol}{\centering\fontsize{5.8}{6.2}\selectfont #2}}}

\begin{document}
\title{\textbf{Perceptual Distributed Image Compression via Controlled Stochastic Reconstruction}}
\author{%
Guojun Xu, Jianwen Xiang, Yaning Xie, Yanchao Yang, and Junwei Zhou*\\[0.5em]
{\small
\begin{minipage}{\linewidth}
\begin{center}
School of Artificial Intelligence\\
Wuhan University of Technology, Wuhan, China\\
\texttt{\{guojunxu,jwxiang,xieyaning,yangyc\}@whut.edu.cn},
\texttt{junweizhou@msn.com}
\end{center}
\end{minipage}}
}
\maketitle
\thispagestyle{empty}

\begingroup
\renewcommand{\thefootnote}{}
\footnotetext{*Corresponding author}
\addtocounter{footnote}{-1}
\endgroup

% Offset the class's negative abstract skip for this compact author block.
\vspace*{12pt}
\begin{abstract}
\vspace{6pt}
Distributed image compression (DIC) reduces transmission cost by exploiting correlated side information (SI) available only at the decoder. Existing perceptual DIC methods exploit SI to improve visual quality, at the cost of increased pixel distortion. However, these methods offer limited insight into how SI affects the perception-distortion (P-D) trade-off. We analyze this P-D behavior under a local Gaussian approximation, using reconstruction scale and source--reconstruction correlation in the DIC setting. Controlled stochastic refinement can restore local variance suppressed
by compression, while better utilization of SI can increase
source--reconstruction correlation and reduce the associated pixel-level distortion. Guided by the analysis, we propose SPDIC, a perceptual DIC framework based on controlled stochastic reconstruction that performs stochastic latent refinement under decoder-side SI guidance. Textual SI conditions a pretrained denoising network during stochastic refinement, while multiscale visual SI is introduced to enhance source--reconstruction correlation. Experiments on KITTI Stereo and Cityscapes show perceptual gains across multiple bitrates. Ablation studies further support the roles of stochastic refinement and decoder-side SI. The project page is available at
\href{https://mommqq.github.io/SPDIC-Demo}{https://github.com/Mommqq/SPDIC}.
\end{abstract}

\section{Introduction}

Distributed image compression (DIC) exploits correlated side information (SI) available only at the decoder to reduce the transmission cost of a target image. Its theoretical foundation originates from distributed source coding. The Slepian--Wolf theorem establishes that separate encoding with joint decoding can achieve the same asymptotic lossless sum-rate limit as joint encoding~\cite{ref13}, while Wyner--Ziv extends this setting to lossy coding with decoder-only SI~\cite{ref14}. Recent learning-based DIC methods have substantially improved
reconstruction fidelity by exploiting inter-image correlation. NDIC~\cite{ndic} extracts common information from correlated views, ATN~\cite{atn} employs cross-attention for feature interaction, NDSC~\cite{ndsc} develops conditional vector quantization, and LDMIC~\cite{ldmic} jointly reconstructs separately encoded views. These methods demonstrate the effectiveness of decoder-side SI for reducing reconstruction distortion.

Beyond pixel fidelity, perceptual compression considers whether the reconstruction preserves visually plausible image statistics \cite{dcc2}. Blau and Michaeli~\cite{ref2} formalized the perception-distortion (P-D) trade-off, showing that improved perceptual quality can incur additional distortion. Hamdi and G\"und\"uz~\cite{hamdiSI2023} further studied rate-distortion-perception
limits in the presence of SI. In perceptual DIC, MDIC~\cite{mdic} exploits multimodal SI for extremely low-bitrate reconstruction, while CODIC~\cite{codic} jointly optimizes distortion and perception. These studies establish the effectiveness
of perceptual optimization in DIC, but do not fully explain how decoder-only SI affects the distortion cost associated with perceptual reconstruction.

At a given coding rate, distortion-oriented reconstruction can suppress uncertain local variations in order to reduce pixel-wise error, leading to over-smoothed textures. Perceptual methods use generative models to restore fine details and local variance, but generated content may deviate from the source, increasing pixel distortion. In DIC, decoder-only SI can guide local variance restoration and help maintain source--reconstruction correlation. This motivates analyzing the P-D behavior through reconstruction scale of variation and source--reconstruction correlation.

To characterize these effects, we describe reconstruction statistics using the scale
factor $\beta$ and the source--reconstruction correlation $\rho$. The analysis
shows that restoring $\beta$ toward one improves local variance matching, while
the associated distortion depends on $\rho$. A larger
$\rho$ reduces this distortion cost and narrows the local trade-off region. The analysis motivates two complementary objectives: controlling stochastic refinement so that reconstruction variation remains within a useful P-D regime, and exploiting decoder-only SI to support higher source--reconstruction correlation.

Guided by this analysis, we propose a perceptual DIC framework based on controlled stochastic reconstruction, termed SPDIC. The target image is independently encoded without access to the correlated image. At the decoder, Gaussian perturbation is introduced into the transmitted latent representation, and a network initialized
from pretrained denoising weights~\cite{sd2} performs stochastic latent refinement. Textual SI extracted from the correlated image using BLIP-2~\cite{blip2} and CLIP~\cite{clip} provides semantic conditioning, while multiscale visual SI supplies spatial guidance during reconstruction. The stochastic branch restores additional local variation, and decoder-side SI
constrains the resulting reconstruction toward target-consistent content. Experiments on KITTI Stereo and Cityscapes demonstrate perceptual improvements across multiple bitrates. Component ablations further examine the roles of controlled stochastic refinement and multimodal SI.

% The main contributions of this work are summarized as follows:
% \begin{itemize}
%     \item We provide a local Gaussian analysis of perceptual DIC and characterize
%     its P-D behavior through reconstruction scale and target correspondence,
%     revealing their complementary effects on variance restoration and distortion.

%     \item Guided by the analysis, we propose SPDIC, which introduces controlled
%     stochastic latent refinement to restore reconstruction variation and uses
%     decoder-only textual and multiscale visual SI to constrain the stochastic
%     reconstruction.

%     \item Experiments on KITTI Stereo and Cityscapes demonstrate perceptual
%     improvements at low bitrates. Component ablations, loss-weight evaluation,
%     and local reconstruction statistics further examine the roles of stochastic
%     refinement and decoder-side SI.
% \end{itemize}

\section{Method}
\label{sec:method}

\subsection{Local P-D Analysis}
\label{sec:analysis}

At a given coding rate, we consider the corresponding source and reconstruction samples within a local image block and channel. Their marginal distributions
are 
\begin{equation}
    X\sim\mathcal N(\mu_X,\sigma_X^2),\qquad
    \hat X\sim\mathcal N(\mu_{\hat X},\sigma_{\hat X}^2).
    \label{eq:local_gaussian}
\end{equation}

For nonzero variances, we define
\begin{equation}
    \delta=\mu_X-\mu_{\hat X},\qquad
    \beta=\frac{\sigma_{\hat X}}{\sigma_X},\qquad
    \rho=\frac{\operatorname{Cov}(X,\hat X)}
    {\sigma_X\sigma_{\hat X}},
    \label{eq:parameters}
\end{equation}
where $\operatorname{Cov}(X,\hat X)
=\mathbb{E}[(X-\mu_X)(\hat X-\mu_{\hat X})]$ denotes the covariance between the source and reconstruction. Accordingly, $\beta$ measures the reconstruction standard-deviation scale and $\rho$ characterizes the correspondence between source and reconstruction. The squared-error
distortion can then be written as
\begin{equation}
    D=\mathbb E[(X-\hat X)^2]
    =\delta^2+\sigma_X^2(1+\beta^2-2\rho\beta).
    \label{eq:distortion}
\end{equation}

Under the local Gaussian approximation, we define the
source-to-reconstruction Kullback--Leibler (KL) divergence as
\begin{equation}
    P_G=
    \frac{1}{2}
    \left[
    \log\beta^2+
    \frac{1+\delta^2/\sigma_X^2}{\beta^2}-1
    \right].
    \label{eq:perception}
\end{equation}

Here $P_G$ describes only the discrepancy between local Gaussian marginals.
It is used as a statistical quantity in the following analysis.

To isolate the effects of reconstruction scale and source--reconstruction correlation, we consider the mean-matched case $\delta=0$. For the fixed $0<\rho<1$, differentiating
Eqs.~\eqref{eq:distortion} and~\eqref{eq:perception} with respect to $\beta$
gives
\begin{equation}
    \frac{\partial D}{\partial\beta}
    =2\sigma_X^2(\beta-\rho),\qquad
    \frac{\partial P_G}{\partial\beta}
    =\frac{\beta^2-1}{\beta^3}.
    \label{eq:grad_beta}
\end{equation}

\begin{figure}[t]
    \centering
    \includegraphics[width=0.8\linewidth]{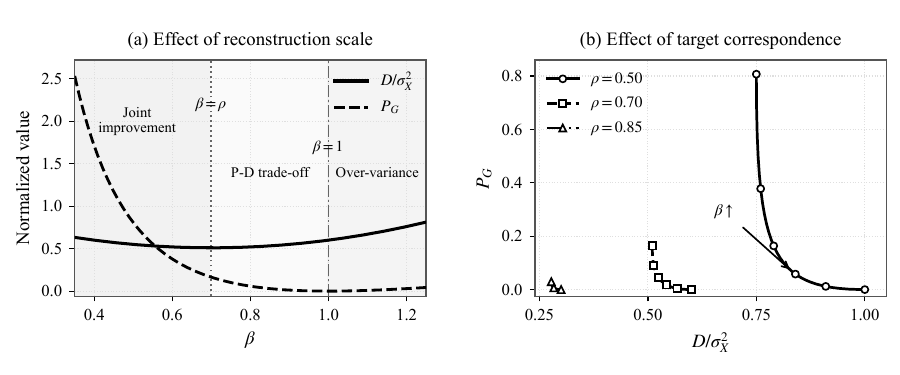}
    \caption{Local Gaussian P-D analysis. (a) Effect of $\beta$ under fixed $\rho$. (b) Stronger correspondence reduces the distortion cost of variance restoration.}
    \label{fig:pd_analysis}
\end{figure}

As illustrated in Fig.~\ref{fig:pd_analysis}(a), for $0<\beta<\rho$, increasing $\beta$
reduces both $D$ and $P_G$, indicating insufficient reconstruction
variation. For $\rho<\beta<1$, increasing $\beta$ continues to reduce
$P_G$ but increases $D$, forming the local P-D trade-off region. For
$\beta>1$, both $D$ and $P_G$ increase with $\beta$. These relations indicate
that useful variance restoration should remain controlled and avoid the
over-variance region.

Within $\rho<\beta<1$, the slope of the local P-D curve is
\begin{equation}
    \frac{dP_G}{dD}
    =
    \frac{\beta^2-1}
    {2\sigma_X^2\beta^3(\beta-\rho)},
    \label{eq:pd_gradient}
\end{equation}
which satisfies
\begin{equation}
    \lim_{\beta\rightarrow\rho^+}\frac{dP_G}{dD}=-\infty,
    \qquad
    \lim_{\beta\rightarrow1^-}\frac{dP_G}{dD}=0.
    \label{eq:pd_limits}
\end{equation}

Thus, when moving away from the distortion-minimizing point $\beta=\rho$, initial variance restoration produces a relatively large
reduction in local distributional discrepancy, while the benefit gradually
decreases as $\beta$ approaches one.

The effect of source--reconstruction correlation follows from
\begin{equation}
    \frac{\partial D}{\partial\rho}
    =-2\beta\sigma_X^2<0.
    \label{eq:grad_rho}
\end{equation}

For fixed source statistics, simultaneous changes in $\beta$ and $\rho$ give
\begin{equation}
    dD=
    2\sigma_X^2
    \left[
    (\beta-\rho)d\beta-\beta d\rho
    \right].
    \label{eq:joint_gradient}
\end{equation}

In the trade-off region, increasing $\beta$ restores local variation but
tends to increase distortion, whereas stronger $\rho$ has the opposite effect. The same relation is reflected by the distortion difference between the two characteristic points,
\begin{equation}
    D(\beta=1)-D(\beta=\rho)
    =(1-\rho)^2\sigma_X^2,
    \label{eq:cost}
\end{equation}
which decreases as $\rho$ increases. The corresponding trade-off interval has width
$\Delta\beta=1-\rho$. Increasing $\rho$ simultaneously
narrows the interval $\beta\in[\rho,1]$ and reduces the distortion required to move from the distortion-minimizing scale toward local variance matching. In DIC, decoder-only SI provides additional target-related information that can constrain reconstruction and support a larger effective source--reconstruction correlation $\rho$. When improved SI utilization
leads to a larger $\rho$, Eq.~\eqref{eq:cost} shows that the distortion cost of variance restoration decreases, allowing $\beta$ to approach the variance-matching point $\beta=1$ under a smaller distortion penalty. When $\rho\rightarrow1$, both $\Delta\beta$ and $\Delta D$ approach zero, and the two characteristic points coincide, as shown in Fig.~\ref{fig:pd_analysis}(b).

The analysis provides a unified interpretation of recent perceptual DIC methods. CODIC~\cite{codic} can be interpreted as progressively establishing source--reconstruction correlation, introducing generative variation to restore the reconstruction scale, and jointly balancing the two effects through perceptual optimization. MDIC~\cite{mdic} selectively combines visual SI and compressed features to strengthen target-related constraints. These methods therefore implicitly coordinate the effects associated with $\rho$ and $\beta$. Motivated by the analysis, the following SPDIC explicitly uses controlled stochastic refinement to encourage variance restoration toward $\rho\leq\beta\leq1$, while decoder-side SI supports source--reconstruction correlation.

% The above analysis provides a qualitative direction for the reconstruction strategy. Controlled stochasticity is used to restore insufficient variation, with the desired behavior lying toward the interval $\rho\leq\beta\leq1$ rather than the over-variance regime. Decoder-side SI is
% then used to constrain the stochastic reconstruction and preserve target correspondence. The quantities $\beta$ and $\rho$ serve as analysis variables
% rather than explicit optimization targets, and the following SPDIC implementation realizes these two effects indirectly.

\begin{figure}[t]
    \centering
    \includegraphics[width=0.97\linewidth]{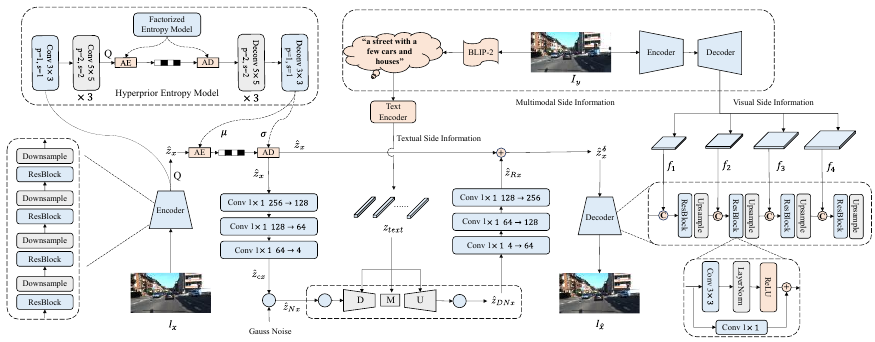}
    \caption{Overview of SPDIC. The target latent is entropy-coded and transmitted. At the decoder, controlled stochastic latent refinement is conditioned by textual SI, while multiscale visual SI guides reconstruction. AE and AD denote arithmetic encoding and decoding.}
    \label{fig:model}
\end{figure}

\subsection{Controlled Stochastic Reconstruction}
\label{sec:stochastic}

Figure~\ref{fig:model} instantiates the preceding statistical analysis in the decoder. SPDIC does not explicitly optimize the analytical variables $\beta$ or $\rho$. Instead, it introduces controlled latent variation and uses decoder-side SI to constrain the resulting reconstruction. 

% The former qualitatively corresponds to restoring an insufficient reconstruction scale, while the latter helps preserve target correspondence.

The target encoder has access only to $I_x$. It produces the latent
representation
\begin{equation}
    z_x=E_x(I_x),\qquad
    \hat z_x=Q(z_x),
    \label{eq:target_encoding}
\end{equation}
where $Q$ denotes quantization. A hyperprior entropy model~\cite{ref5}
estimates the probability distributions of $\hat z_x$ and the corresponding
hyperlatent $\hat z_x^h$ for arithmetic coding. As in standard learned image
compression, uniform noise approximates quantization during training, whereas
discrete quantization is used at inference. The correlated image $I_y$ is not
accessible to the target encoder and is used only at the decoder.

To introduce reconstruction variation, a lightweight channel adapter $E_{\mathrm{ch}}$ first maps the received latent to a compact representation,
\begin{equation}
    \hat{z}_{cx}=E_{\mathrm{ch}}(\hat z_x).
    \label{eq:channel_adapter}
\end{equation}

Given a prescribed noise level $t$, we perturb the
compact latent as
\begin{equation}
    z_n=
    \sqrt{\bar\alpha_t}\,\hat{z}_{cx}+
    \sqrt{1-\bar\alpha_t}\,\varepsilon,
    \qquad
    \varepsilon\sim\mathcal N(0,I),
    \label{eq:noise}
\end{equation}
where $\bar\alpha_t$ determines the perturbation strength.

The perturbed latent is then processed by a conditional refinement network
initialized from the pretrained Stable Diffusion V2 denoising U-Net~\cite{sd2}.
We retain its latent-space architecture and pretrained image prior, but SPDIC
does not perform conventional iterative diffusion sampling. Given textual
conditioning $z_{text}$, the network output is denoted by
$\epsilon_\theta(z_n,t,z_{text})$, and the refined latent is written as
\begin{align}
    \hat{z}_{DNx}
    &=
    \frac{
    z_n-
    \sqrt{1-\bar\alpha_t}\,
    \epsilon_\theta(z_n,t,z_{text})
    }
    {\sqrt{\bar\alpha_t}}
    \nonumber\\
    &=
    \hat{z}_{cx}+
    \lambda_t
    \left[
    \varepsilon-
    \epsilon_\theta(z_n,t,z_{text})
    \right],
    \qquad
    \lambda_t=
    \sqrt{\frac{1-\bar\alpha_t}{\bar\alpha_t}}.
    \label{eq:refinement}
\end{align}

Eq.~\eqref{eq:refinement} separates the received latent component
$z_{cx}$ from a noise- and condition-dependent correction. This correction
provides additional degrees of variation beyond the compressed representation. Its magnitude is influenced by the prescribed perturbation
level, the conditional refinement network, and the reconstruction objective.
Therefore, the stochastic branch is intended to recover insufficient
variation while avoiding uncontrolled perturbation, consistent with the Sec.~\ref{sec:analysis}.

A channel decoder maps the refined representation back to the target latent
dimension. The received latent is retained through a residual connection,
\begin{equation}
    \hat z_x^\delta
    =
    \hat z_x+D_{\mathrm{ch}}(\hat{z}_{DNx}).
    \label{eq:residual_latent}
\end{equation}

This residual formulation preserves information carried by the transmitted
representation while allowing the refinement branch to supplement local
variation.

Notably, SPDIC is not trained as a standard diffusion model. We do not
introduce an additional noise-prediction objective for
$\epsilon_\theta$. The stochastic branch follows the same single
perturbation-and-refinement computation during training and inference, and its
parameters are optimized through the final image reconstruction objective.
Inference therefore requires one Gaussian perturbation and one evaluation of the refinement network rather than an iterative denoising process.

\subsection{SI-Guided Reconstruction and Optimization}
\label{sec:si_guidance}

The stochastic refinement in Sec.~\ref{sec:stochastic} restores additional
variation, but variation alone does not guarantee consistency with the target
image. The analysis in Sec.~\ref{sec:analysis} shows that the distortion
associated with variance restoration depends on source--reconstruction correlation.
SPDIC therefore uses the decoder-only correlated image $I_y$ to constrain the
stochastic reconstruction at semantic and spatial levels.

For semantic conditioning, BLIP-2~\cite{blip2} generates a textual description
from the correlated image, which is subsequently encoded by the CLIP text
encoder~\cite{clip}:
\begin{equation}
    T_y=B_2(I_y),\qquad
    z_{text}=E_{\mathrm{CLIP}}(T_y).
    \label{eq:text}
\end{equation}

The resulting embedding conditions the refinement network in
Eq.~\eqref{eq:refinement}. It provides scene-level information that restricts
the semantic direction of the noise-dependent correction and reduces
unconstrained semantic drift. However, textual descriptions alone cannot
specify fine spatial structures or view-dependent details.

We therefore also extract multiscale visual features directly from $I_y$,
\begin{equation}
    F_y=\{f_1,f_2,f_3,f_4\}
    =D_y(E_y(I_y)),
    \label{eq:visual_features}
\end{equation}
where the four feature maps correspond to successive reconstruction scales.
They are injected into the corresponding decoder stages through multiscale
connections and feature-modulation blocks. These visual features provide spatial information that complements the scene-level textual condition. The final reconstruction is
\begin{equation}
    I_{\hat x}
    =
    G_{\mathrm{dec}}
    (\hat z_x^\delta,F_y).
    \label{eq:reconstruction}
\end{equation}

Textual SI conditions semantic latent refinement, while visual SI supplies spatial guidance during image reconstruction. We do not assume that either branch explicitly optimizes the
analytical correlation $\rho$. Instead, they provide target-related constraints intended to preserve correspondence as additional variation is introduced. 

The coded rate contains the target latent and its hyperlatent:
\begin{equation}
L_R =
\frac{1}{HW}
\left(
\mathbb{E}\!\left[-\log_2 p(\hat z_x|\hat z_x^h)\right]
+
\mathbb{E}\!\left[-\log_2 p(\hat z_x^h)\right]
\right).
\end{equation}

For reconstruction, we use pixel mean squared error (MSE) as the distortion term and
LPIPS~\cite{lpips} as the perceptual term,
\begin{equation}
    \mathcal L_D=
    \frac{\|I_x-I_{\hat x}\|_2^2}{3HW},
    \qquad
    \mathcal L_P=
    \operatorname{LPIPS}(I_x,I_{\hat x}),
    \label{eq:quality_losses}
\end{equation}
where $H$ and $W$ denote the image height and width. The complete objective is
\begin{equation}
    \mathcal L=
    \lambda\mathcal L_R+
    \gamma\mathcal L_D+
    (1-\gamma)\mathcal L_P.
    \label{eq:loss}
\end{equation}

Here $\lambda$ determines the rate operating point and $\gamma$ controls the empirical balance between pixel fidelity and perceptual supervision. The local Gaussian discrepancy $P_G$ is used to interpret the statistical behavior of reconstruction, whereas LPIPS provides the practical perceptual supervision during training.

\section{Experiments}
\subsection{Experimental Setup}
We train and evaluate on KITTI Stereo~\cite{b33} and Cityscapes~\cite{b36}. KITTI uses 1576 training pairs and a 790-pair evaluation split. Cityscapes uses 2975 training, 500 validation, and 1525 test pairs. KITTI images are center-cropped to $370\times740$ and resized to $128\times256$, while Cityscapes images are resized directly to $128\times256$.

Training uses four NVIDIA L40 GPUs, batch size 16, $\gamma=0.9$ and an initial learning rate of $10^{-4}$. Each rate point is trained for approximately 250 epochs. 

PSNR measures pixel fidelity. LPIPS~\cite{lpips} and DISTS~\cite{dists} measure paired feature discrepancies, while FID~\cite{fid} and KID~\cite{kid} measure distribution-level feature discrepancies. Baselines comprise NDIC~\cite{ndic}, ATN~\cite{atn}, NDSC~\cite{ndsc}, LDMIC~\cite{ldmic}, MDIC~\cite{mdic}, and CODIC~\cite{codic}. 

\begin{figure}[t]
 \centering
 \includegraphics[width=\linewidth]{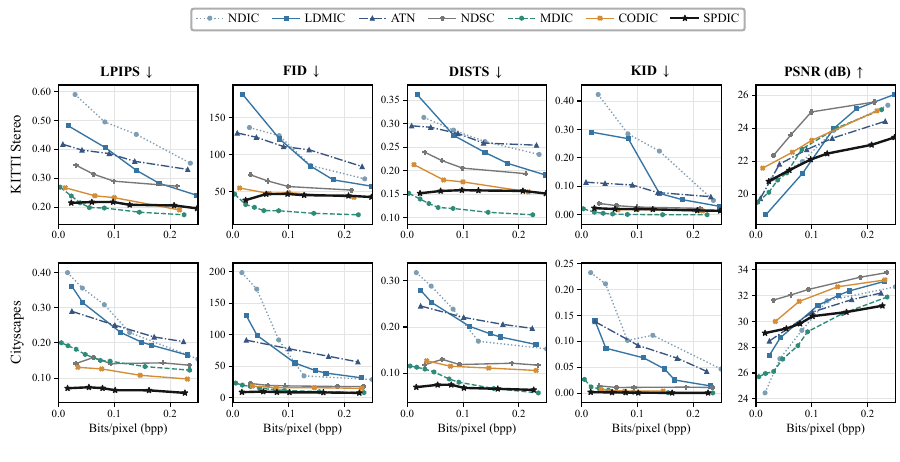}
 \caption{Rate--quality comparisons on KITTI Stereo (top) and Cityscapes (bottom). Lower LPIPS, FID, DISTS, and KID and higher PSNR are better. }
 \label{fig:perception}
\end{figure}

\subsection{Main Results}

\textit{1) Quantitative Comparison.} Figure~\ref{fig:perception} compares SPDIC with existing DIC methods in terms of perceptual quality and distortion. On Cityscapes, SPDIC achieves favorable perceptual performance across the evaluated bitrates, particularly in LPIPS and DISTS, while its PSNR remains lower than the strongest distortion-oriented operating points. On KITTI Stereo, the results are more mixed: SPDIC remains competitive at low rates, whereas MDIC performs better on several metrics at higher rates.

SPDIC exhibits lower PSNR than several competing methods at some operating points. This behavior is consistent with the analysis in
Sec.~\ref{sec:analysis}. SPDIC preserves additional reconstruction variation
through stochastic refinement instead of optimizing solely for pixel-wise fidelity. Within the trade-off region, restoring this variation improves local
distributional matching but can increase MSE when source--reconstruction correlation is imperfect. The recovered high-frequency details may therefore be perceptually
plausible without exactly matching the target pixels, resulting in lower PSNR. SI cannot completely eliminate the associated distortion.

\begin{figure}[t]
 \centering
 \begingroup
 \setlength{\tabcolsep}{1pt}
 \setlength{\fboxsep}{0pt}
 \setlength{\fboxrule}{0.35pt}
 \setlength{\visualcol}{\dimexpr\linewidth*2/11-2pt\relax}
 \setlength{\visualzoomwidth}{\dimexpr\visualcol/2-1.5pt\relax}
 \begin{tabular}{@{}ccccc@{}}
 {\scriptsize\bfseries Ground truth} & {\scriptsize\bfseries ATN} &
 {\scriptsize\bfseries MDIC} & {\scriptsize\bfseries CODIC} &
 {\scriptsize\bfseries SPDIC (Ours)}\\[2pt]
 % \visualmaink{data/qualitative/kitti_matched_0042/gt.png} &
 % \visualmaink{data/qualitative/kitti_matched_0042/atn.png} &
 % \visualmaink{data/qualitative/kitti_matched_0042/mdic.png} &
 % \visualmaink{data/qualitative/kitti_matched_0042/codic.png} &
 % \visualmaink{data/qualitative/kitti_matched_0042/spdic.png}\\[-4pt]
 % \visualzoomk{data/qualitative/kitti_matched_0042/gt.png} &
 % \visualzoomk{data/qualitative/kitti_matched_0042/atn.png} &
 % \visualzoomk{data/qualitative/kitti_matched_0042/mdic.png} &
 % \visualzoomk{data/qualitative/kitti_matched_0042/codic.png} &
 % \visualzoomk{data/qualitative/kitti_matched_0042/spdic.png}\\[-4pt]
 % \visualstat{orange!12}{bpp/PSNR$\uparrow$/LPIPS$\downarrow$} &
 % \visualstat{orange!12}{0.0440/21.64/0.4726} &
 % \visualstat{orange!12}{0.0937/19.72/0.2321} &
 % \visualstat{orange!12}{0.0749/21.65/0.3217} &
 % \visualstat{violet!11}{\textbf{0.0221/23.89/0.2457}}\\[4pt]
 \visualmainc{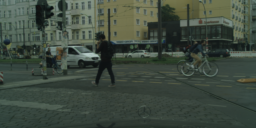} &
 \visualmainc{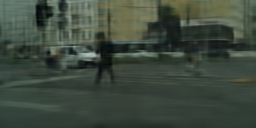} &
 \visualmainc{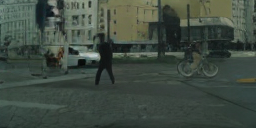} &
 \visualmainc{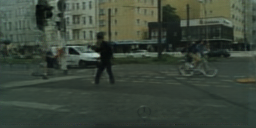} &
 \visualmainc{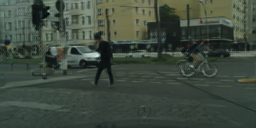}\\[-4pt]
 \visualzoomc{data/qualitative/city_matched_0336/gt.png} &
 \visualzoomc{data/qualitative/city_matched_0336/atn.png} &
 \visualzoomc{data/qualitative/city_matched_0336/mdic.png} &
 \visualzoomc{data/qualitative/city_matched_0336/codic.png} &
 \visualzoomc{data/qualitative/city_matched_0336/spdic.png}\\[-4pt]
 \visualstat{orange!12}{bpp/PSNR$\uparrow$/LPIPS$\downarrow$} &
 \visualstat{orange!12}{0.0191/30.04/0.4064} &
 \visualstat{orange!12}{0.0412/26.22/0.2373} &
 \visualstat{orange!12}{0.0299/28.49/0.2024} &
 \visualstat{violet!11}{\textbf{0.0149/26.80/0.1150}}
 \end{tabular}
 \endgroup
 \caption{The qualitative comparison on Cityscapes.}
 \label{fig:visual}
\end{figure}

\textit{2) Qualitative Comparison.}
Figure~\ref{fig:visual} shows that SPDIC preserves clearer object contours and finer local structures at low bitrates. Compared with ATN, it alleviates
over-smoothing, while compared with MDIC and CODIC, it retains more target-relevant local details. This is consistent with stochastic variation
restoration constrained by decoder-side SI.

\subsection{Ablation and Mechanistic Analysis}

\begin{table}[t]
\centering
\caption{Ablation of model components and loss weight.
$\Delta$-metric values represent average metric differences over the common
bitrate range, relative to full SPDIC in (a) and $\gamma=1$ in (b).
Higher $\Delta$PSNR and lower $\Delta$LPIPS/$\Delta$DISTS are better.}
\label{tab:ablation}
\scriptsize
\setlength{\tabcolsep}{2.2pt}
\renewcommand{\arraystretch}{1.05}

\begin{tabular}{@{}lrrr@{\hspace{0.8em}}crrr@{}}
\toprule
\multicolumn{4}{c}{(a) Component ablation} &
\multicolumn{4}{c}{(b) Loss weight} \\
\cmidrule(r{0.4em}){1-4}
\cmidrule(l{0.4em}){5-8}
Variant &
$\Delta$PSNR &
$\Delta$LPIPS &
$\Delta$DISTS &
$\gamma$ &
$\Delta$PSNR &
$\Delta$LPIPS &
$\Delta$DISTS \\
\midrule

Full SPDIC
& 0.0000 & 0.0000 & 0.0000
& 0.0 & $-7.3024$ & $-0.0673$ & $-0.0580$ \\

w/o stochasticity
& $+0.6807$ & $+0.0522$ & $+0.0522$
& 0.3 & $-4.0537$ & $-0.0585$ & $-0.0543$ \\

w/o visual SI
& $-0.8222$ & $+0.0182$ & $+0.0179$
& 0.7 & $-2.2740$ & $-0.0755$ & $-0.0630$ \\

w/o textual SI
& $-0.9135$ & $+0.0161$ & $+0.0193$
& 0.9 & $-1.3966$ & $\mathbf{-0.0836}$ & $\mathbf{-0.0686}$ \\

w/o textual + visual SI
& $-1.0378$ & $+0.0408$ & $+0.0251$
& 1.0 & 0.0000 & 0.0000 & 0.0000 \\

\bottomrule
\end{tabular}
\end{table}

As shown in Table~\ref{tab:ablation}(a), removing stochastic refinement improves PSNR but degrades both LPIPS and DISTS. This agrees with the local
P-D analysis, where restoring reconstruction variation improves perceptual
quality at the cost of increased distortion.

Removing multimodal SI degrades PSNR and perceptual quality. Removing either branch individually also weakens the full model, indicating
that semantic and spatial guidance provide complementary constraints for
stochastic reconstruction.

Table~\ref{tab:ablation}(b) evaluates the weight $\gamma$. Reducing $\gamma$ increases perceptual supervision but progressively sacrifices PSNR. Pure perceptual supervision further enlarges the distortion loss without improving LPIPS. Among the tested settings, $\gamma=0.9$ provides the
best perceptual performance while retaining substantial pixel fidelity.

% \FloatBarrier
\section{Conclusion}
We analyzed perceptual DIC through reconstruction scale and source--reconstruction correlation under a local Gaussian approximation. The analysis shows that
restoring variation can improve local distributional matching at a distortion cost, while stronger correspondence reduces this penalty. Guided by this
interpretation, SPDIC combines controlled stochastic latent refinement with decoder-only textual and multiscale visual SI. Experiments show
consistent perceptual benefits together with the expected fidelity trade-off. A limitation is that $\beta$ and $\rho$ are used as analytical
descriptors rather than explicitly controlled network variables.

\section*{References}
\bibliographystyle{IEEEbib}
\bibliography{refs}
\end{document}